\documentclass[10pt,twocolumn,letterpaper]{article}

\usepackage[pagenumbers]{cvpr} 

\newcommand{\bx}{\mathbf{x}}
\newcommand{\by}{\mathbf{y}}
\newcommand{\bc}{\mathbf{c}}
\newcommand{\beps}{\boldsymbol{\epsilon}}
\newcommand{\methodname}{Pair2Scene}

\definecolor{cvprblue}{rgb}{0.21,0.49,0.74}
\usepackage[pagebackref,breaklinks,colorlinks,allcolors=cvprblue]{hyperref}

\usepackage{algorithm,algpseudocode}
\usepackage{algorithmicx}

\usepackage{graphicx}
\usepackage{amssymb}
\usepackage{booktabs}

\usepackage[utf8]{inputenc} 
\usepackage[T1]{fontenc}    
\usepackage{url}            
\usepackage{booktabs}       
\usepackage{amsfonts}       
\usepackage{nicefrac}       
\usepackage{microtype}      
\usepackage{xcolor}         

\usepackage{color}
\usepackage{amsmath}
\usepackage{amssymb}
\usepackage{mathtools}
\usepackage{arydshln}
\usepackage{amsthm}
\usepackage{bm}
\usepackage{enumitem}
\usepackage{multirow}
\usepackage{cuted}

\usepackage{tikz}

\def\confName{CVPR}
\def\confYear{2027}

\title{Pair2Scene: Training-Free Composition of Diffusion Priors for Multi-Person Motion Synthesis}

\author{
	Hyunsoo Lee \hspace{10mm} 
	Jonghyun Choi$^{\dagger}$ \\ 
	Seoul National University \\
	{\tt\small \{philip21,\,jonghyunchoi\}@snu.ac.kr}
}

\begin{document}
\maketitle
\def\thefootnote{$\dagger$}\footnotetext{Corresponding author. JC is with ECE, IPAI, ASRI at SNU.}


\begin{strip}
	\vspace{-8mm}
    \centering
    \includegraphics[width=\textwidth]{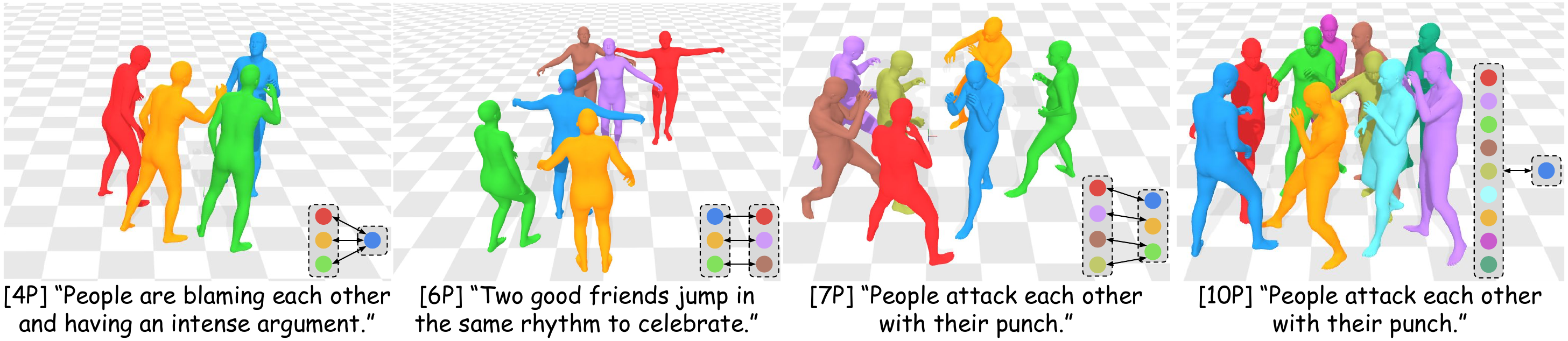}
    \vspace{-6mm}
    \captionof{figure}{
    \textbf{\methodname~turns two-person motion priors into coherent multi-person scenes without additional training.} 
    Guided by pairwise text prompts and interaction graphs, our method synthesizes diverse interactions.
    The examples feature multiple characters with different interaction patterns and group structures.}
    \vspace{3mm}
    \label{fig:teaser}
\end{strip}

\begin{abstract}
Generating coordinated multi-person motion is challenging since data are scarce and each person may interact with several partners.
A pretrained two-person motion diffusion model provides a strong coupled prior, but applying it independently across interaction pairs yields incompatible motions for shared people.
We introduce Pair2Scene, a training-free framework for multi-person motion synthesis from pairwise interaction descriptions.
Our method combines each person's motion predictions across interacting pairs and then re-evaluates each pair with the same model using the combined motions and the pair's interaction description.
We also apply capsule-based collision avoidance and user-specified group layout control to limit body-part overlap and encourage cohesion within groups and separation between groups.
Experiments on the InterHuman test set demonstrate strong performance in two-person motion generation using multiple pretrained models.
Evaluations on 3- to 5-person interaction graphs demonstrate strong performance in terms of physical metrics and human evaluations, with low computational cost.
Project website: \url{https://hleephilip.github.io/Pair2Scene}
\vspace{-8mm}
\end{abstract}

\vspace{-6mm}

\section{Introduction}
\label{sec:intro}

Human motion generation supports character animation~\cite{peng2018deepmimic,peng2021amp,zhang2024mimicmotion,truong2024pdp,cohan2024flexible,yun2025anymole,ji2025sport,zhang2026co}, simulation~\cite{luo2023perpetual,feng2025physhmr,watanabe2025simdiff,tashakori2025flexmotion,xing2026interphys,huang2026phymotion}, and personalized motion synthesis~\cite{qian2025personaanimator,kim2025personabooth,andreou2025lead,zhang2025primal}.
Diffusion models~\cite{sohl2015deep,ho2020denoising,song2020denoising,song2020score} and flow matching~\cite{lipman2022flow,liu2022flow,tong2024improving,tong2023simulation} have advanced text-conditioned single-person motion generation~\cite{tevet2022human,hu2023motion,karunratanakul2023guided,zhong2023attt2m,wang2023fg,guo2024momask,cuba2025flowmotion,hwang2026scalemogen}.
Constructing an interactive scene, however, requires specifying how several people move together, rather than merely generating plausible motions for each individual.
For example, a scene may contain several conversational groups whose members interact at close range while the groups remain spatially distinct.
Such scenes require coordinating plausible interactions and arranging people in space, as illustrated in Figure~\ref{fig:teaser}.

Learning these behaviors directly for arbitrary groups is difficult since synchronized multi-person motion data are scarce and the number of possible combinations of group size, interaction type, and spatial arrangement grows rapidly.
Recent approaches~\cite{shafir2024human,fan2024freemotion,chang2025large,huang2026unified} address this scarcity by training number-flexible generators on single- and two-person data~\cite{guo2022generating,xu2024inter,liang2024intergen} or by learning planning modules around pretrained two-person models.
These strategies support larger groups but require task-specific training.
A complementary approach is to reuse a pretrained two-person motion diffusion model~\cite{liang2024intergen,ruiz2024in2in,fan2024freemotion,wang2025timotion} to predict coordinated motions for each interacting pair without additional training.

Existing training-free methods follow this approach: \textit{Xu et al.}~\cite{Xu2025} average pairwise motion predictions with geometric guidance, while PINO~\cite{ota2025pino} optimizes diffusion noise and supports spatial controls.
However, when a person interacts with several partners, each pair can predict a different motion for that same person.
Averaging these predictions gives one motion, but can alter the relationships predicted for the individual pairs.
Plausible interactions also require limiting overlap between moving body parts, while arranging several groups requires specifying who gathers together and which groups remain separated.
The challenge is therefore to reconcile the pairwise predictions while allowing users to arrange people into groups.

We propose \textbf{\methodname}, a training-free framework for graph-conditioned multi-person motion generation.
At each diffusion step, our method combines the motion predictions made for each person in different interacting pairs into a single motion sequence.
We then re-evaluate each interacting pair with the same pretrained model using the combined motions and the pair's interaction description to guide the refinement.
This post-aggregation prior alignment is combined with capsule-based collision avoidance and user-specified group layout control in a single refinement step.
These controls discourage body-part overlap and let users specify group memberships independently of the pairwise interactions, without retraining the model.

We evaluate two-person motion generation on the InterHuman test set using multiple pretrained models. 
Further experiments test multi-person generation on interaction graphs and demonstrate group layout control in larger scenes.
Our contributions are:
\begin{itemize}
    \item We introduce prior alignment, which re-evaluates each interacting pair after combining motion predictions for each person and guides the overall scene toward plausible pairwise interactions.
    \item We integrate capsule-based collision avoidance to discourage overlap between articulated body parts.
    \item We provide user-specified group layout control to encourage people in the same group to gather together while keeping different groups separated.
    \item We demonstrate strong performance on physical metrics and in human evaluations, along with high computational efficiency, across diverse generation scenarios.
\end{itemize}

\begin{figure*}[t!]
    \centering
    \includegraphics[width=1.0\textwidth]{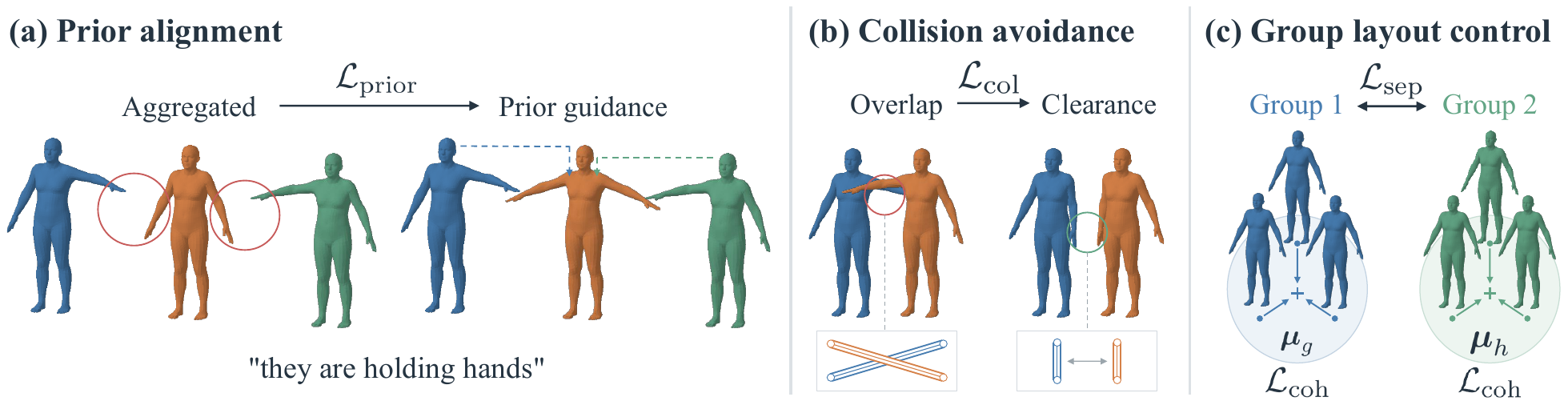}
    \vspace{-4mm}
    \caption{
    \textbf{Illustration of the post-aggregation refinement procedure.}
    (a) Prior alignment encourages consistency with the interaction priors.
    (b) Capsule-based collision avoidance penalizes insufficient margin between body segments.
    (c) Group layout control encourages within-group cohesion and between-group separation.
    }
    \vspace{-1mm}
    \label{fig:method_overview}
\end{figure*}

\section{Related work}
\label{sec:rel_work}

\paragraph{Generative models for motion generation.}

Diffusion models~\cite{sohl2015deep, ho2020denoising, song2020denoising, song2020score} are widely used for text-conditioned human motion generation~\cite{tevet2022human,zhang2023finemogen, zhang2023remodiffuse, dabral2023mofusion, karunratanakul2023guided, chen2023executing, zhang2024motiondiffuse} since their iterative denoising supports diverse and controllable synthesis.
Motion Diffusion Model~\cite{tevet2022human} adapts classifier-free diffusion~\cite{ho2022classifier} to motion with clean-sample prediction, while Guided Motion Diffusion~\cite{karunratanakul2023guided} incorporates spatial constraints during sampling.
Flow matching~\cite{lipman2022flow, liu2022flow,tong2023simulation,tong2024improving} instead learns a continuous transport vector field and has been applied to motion synthesis~\cite{hu2023motion, cuba2025flowmotion}.
Recent approaches further extend this formulation to multi-person motion generation~\cite{huang2026unified}.
Unlike these learned models, our method composes a fixed coupled diffusion prior over a structured multi-person graph without additional training.

\paragraph{Human--human interaction generation.}

Human--human interaction methods~\cite{liang2024intergen,ruiz2024in2in,javed2024intermask,wang2024intercontrol,ruiz2025mixermdm,ghosh2024remos, ruiz2026interact2ar, wang2026intermoe, geng2026disentangled, gomez2026gnochi, lei2026physigen} generate coordinated motions by modeling dependencies between participants.
InterGen~\cite{liang2024intergen} models mutual dependencies through cooperative diffusion, while in2IN~\cite{ruiz2024in2in} adds person-specific action descriptions to the overall interaction text.
InterMask~\cite{javed2024intermask} uses collaborative masked modeling, and MixerMDM~\cite{ruiz2025mixermdm} learns to combine pretrained single- and multi-person diffusion models.
ReMoS~\cite{ghosh2024remos} synthesizes a reacting person's motion conditioned on an observed partner motion sequence. 
These methods capture pairwise coordination, but composing their predictions over an interaction graph requires reconciling multiple proposals for each shared person.
Our method addresses this challenge through proposal aggregation followed by post-aggregation refinement.

\paragraph{Multi-person motion generation.}

Existing multi-person motion methods~\cite{xu2023joint, le2023music, xu2023stochastic, fan2024freemotion,shan2024towards, chang2025large,ota2025pino, Xu2025, yu2026socialgen, huang2026unified} can be broadly divided into training-based and training-free approaches.
Training-based approaches learn number-flexible generators from single- and two-person data~\cite{fan2024freemotion,huang2026unified} or train an additional transition planner around a pretrained two-person model~\cite{chang2025large}.
These methods accommodate varying group sizes but require task-specific training or planning modules.
Training-free approaches instead reuse coupled priors: PINO~\cite{ota2025pino} performs iterative noise optimization for group synthesis, while \textit{Xu et al.}~\cite{Xu2025} average edge-wise proposals with additional collision guidance.
Our method combines proposal aggregation with prior alignment and separate controls for skeletal collision and group layout.

\section{Method}
\label{sec:method}

In this section, we detail the proposed method, \methodname.

\subsection{Preliminaries}
\label{sec:preliminaries}

\paragraph{Notation.} 
We represent a scene by a directed, edge-labeled graph $G=(V,E)$ with $V=\{1,\ldots,N\}$.
Each vertex $i$ represents a person whose motion sequence is $\bx_0^i \in \mathbb{R}^{L\times D}$, and the complete scene state is $\mathbf{X}_0 = (\bx_0^1, \cdots, \bx_0^N)$.
Here, $L$ denotes the number of motion frames, $D$ is the motion feature dimension, and $T$ is the number of diffusion steps.
An edge $(j,i) \in E$ carries a text prompt $\bc_{ij}$ and indicates that person $i$ is conditioned on person $j$. 
We write $\mathcal{N}_i = \{j \mid (j,i) \in E\}$ and $n_i=|\mathcal{N}_i|$ for the incoming neighbors and their count, respectively.
The formulation below assumes $n_i>0$ for every sampled person.
During diffusion sampling, $\bx_{t}^i$ denotes the noisy motion sequence at timestep $t$.

\paragraph{Coupled motion diffusion prior.}

We denote the pretrained coupled motion diffusion prior~\cite{liang2024intergen,ruiz2024in2in} as $F_{\theta}(\cdot, \cdot, \cdot, \cdot)$.
It models the joint relation-conditioned distribution $p_\theta(\bx_0^i,\bx_0^j\mid \bc_{ij})$, where $\bc_{ij}$ describes the interaction between person $i$ and the conditioning person $j$.
Given the noisy motion sequences of person $i$ and the conditioning person $j$ at timestep $t$, $F_\theta(\bx_{t}^i,\bx_{t}^j,\bc_{ij},t)$ predicts person $i$'s clean motion sequence.
We write the deterministic DDIM~\cite{song2020denoising} reverse step from $t$ to $t-1$ as an operator on a noisy input $\bx$ and a clean motion sequence $\hat{\bx}$:
\begin{equation}
    \operatorname{DDIM}(\bx,\hat{\bx},t)=\sqrt{\bar\alpha_{t-1}}\hat{\bx}+\sqrt{\frac{1-\bar\alpha_{t-1}}{1-\bar\alpha_{t}}}\left(\bx-\sqrt{\bar\alpha_{t}}\hat{\bx}\right),
    \label{eq:ddim_transition}
\end{equation}
where $\bar{\alpha}_t$ is the predefined cumulative diffusion coefficient.
Our method keeps the pretrained diffusion model fixed and reuses the same coupled prior across all graph edges.

\subsection{Overview}
\label{sec:method_problem}

\paragraph{Problem formulation.}
Our goal is to sample motion sequences $\{\bx_0^i\}_{i=1}^{N}$ such that each pair $(\bx_0^i,\bx_0^j)$ is plausible under its interaction condition $\bc_{ij}$ for $j\in\mathcal{N}_i$, thereby generating the complete scene state $\mathbf{X}_0$.

\paragraph{Motion sequence sampling.}
At each reverse diffusion step from $t$ to $t-1$, we use $\bx_t^i$ and $\bx_t^j$ to generate a \emph{proposal} $\by_{t-1}^{ij}$ for each directed edge $(j, i)$.
We aggregate the proposals $\{\by_{t-1}^{ij}\}_{j\in\mathcal N_i}$ into a single \emph{aggregated proposal} $\bar{\bx}_{t-1}^i$ for person $i$ (Sec.~\ref{sec:method_aggregation}).
Finally, we refine this aggregated proposal using interaction and geometric constraints to obtain the noisy motion sequence $\bx_{t-1}^i$ at timestep $t-1$ (Sec.~\ref{sec:method_refinement}).

\subsection{Likelihood-based proposal aggregation}
\label{sec:method_aggregation}

Each incoming edge from $j$ produces a proposal for person $i$ as follows:
\begin{equation}
    \by_{t-1}^{ij}=\operatorname{DDIM}(\bx_t^i,F_\theta(\bx_t^i,\bx_t^j,\bc_{ij},t),t).
    \label{eq:reverse_proposal}
\end{equation}
For aggregation, we model these proposals as conditionally independent Gaussian observations of a common motion $\bx$, with shared isotropic covariance $\sigma^2\mathbf I$.
This model assigns equal weight to each proposal and defines the likelihood
\begin{equation}
    \ell_i(\bx)=\prod_{j\in\mathcal N_i}p_{t-1}^{ij}(\by_{t-1}^{ij}\mid\bx)
    =\!\prod_{j\in\mathcal N_i}\mathcal N\!(\by_{t-1}^{ij};\bx,\sigma^2\mathbf I).
    \label{eq:likelihood_def}
\end{equation}
Under this observation model, we choose the aggregated proposal by maximizing the likelihood:
\begin{equation}
    \bar{\bx}_{t-1}^i=\arg\max_{\bx}\log\ell_i(\bx)
    =\frac{1}{n_i}\sum_{j\in\mathcal N_i}\by_{t-1}^{ij}.
    \label{eq:aggregation_reverse}
\end{equation}
Using the same averaging scheme as in Eq.~\eqref{eq:aggregation_reverse}, we define the aggregated clean motion prediction as follows:
\begin{equation}
    \hat{\bx}_0(\bx_t^i)=\frac{1}{n_i}\sum_{j\in\mathcal N_i}F_\theta(\bx_t^i,\bx_t^j,\bc_{ij},t).
    \label{eq:aggregation_clean}
\end{equation}
For fixed $\bx_t^i$ and $t$, the DDIM transition is affine in its clean prediction, so applying it to $\hat{\bx}_0(\bx_t^i)$ yields the same aggregated proposal $\bar{\bx}_{t-1}^i$.

\subsection{Post-aggregation refinement}
\label{sec:method_refinement}

Our method refines $\bar{\bx}_{t-1}^i$ through prior alignment, capsule-based collision avoidance, and user-specified group layout control, combined in Sec.~\ref{sec:method_algorithm}.
Throughout this section, $\bx$ denotes person $i$'s noisy motion sequence at timestep $t-1$, with each loss evaluated at $\bx=\bar{\bx}_{t-1}^i$.
Person and timestep indices are omitted from the losses for brevity.

\subsubsection{Prior alignment}
\label{sec:prior_alignment}

The aggregation in Sec.~\ref{sec:method_aggregation} produces one motion per person, but the resulting scene has not yet been evaluated under each incident interaction condition.
We therefore re-evaluate $F_\theta(\bar{\bx}_{t-1}^i,\bar{\bx}_{t-1}^j,\bc_{ij},t-1)$ for each incoming edge.
These predictions are clean motion sequences, whereas refinement updates a noisy motion sequence.
To convert these predictions into alignment targets at timestep $t-1$, we first recover the reference noise of the aggregated proposal:
\begin{equation}
   \beps_{\mathrm{ref}}^i=\frac{\bar{\bx}_{t-1}^i-\sqrt{\bar\alpha_{t-1}}\hat{\bx}_0(\bx_t^i)}{\sqrt{1-\bar\alpha_{t-1}}}.
    \label{eq:noise_estimates}
\end{equation}
For each incoming edge, we combine its re-evaluated clean motion sequence with the reference noise to define the noisy alignment target $\mathbf u^{ij}$:
\begin{align}
    \mathbf u^{ij}&=\sqrt{\bar\alpha_{t-1}}F_\theta(\bar{\bx}_{t-1}^i,\bar{\bx}_{t-1}^j,\bc_{ij},t-1) \nonumber \\
    &\quad+\sqrt{1-\bar\alpha_{t-1}}\beps_{\mathrm{ref}}^i.
    \label{eq:prior_alignment_target}
\end{align}
The prior alignment loss is the timestep-weighted sum of squared distances from person $i$'s noisy motion $\bx$ to the noisy alignment targets:
\begin{equation}
    \mathcal L_{\mathrm{prior}}(\bx)=\frac{\sqrt{1-\bar\alpha_{t-1}}}{2 n_i}\sum_{j\in\mathcal N_i}\|\bx-\mathbf u^{ij}\|_2^2.
    \label{eq:edge_prior_loss}
\end{equation}
The norm $\| \cdot \|^2_2$ covers the vectorized motion sequence.

\paragraph{Interpretation as score distillation.}
To connect the loss defined in Eq.~\eqref{eq:edge_prior_loss} to score distillation sampling (SDS)~\cite{poole2022dreamfusion}, we express each re-evaluated clean motion sequence as a noise estimate:
\begin{equation}
    \beps_\theta^{ij}=\frac{\bar{\bx}_{t-1}^i-\sqrt{\bar\alpha_{t-1}}F_\theta(\bar{\bx}_{t-1}^i,\bar{\bx}_{t-1}^j,\bc_{ij},t-1)}{\sqrt{1-\bar\alpha_{t-1}}}.
    \label{eq:prior_noise_estimate}
\end{equation}
With the noisy alignment targets held fixed, the gradient at the aggregated proposal is equal to:
\begin{equation}
    \left.\nabla_{\bx}\mathcal L_{\mathrm{prior}}(\bx)\right|_{\bx=\bar{\bx}_{t-1}^i}=\frac{1-\bar\alpha_{t-1}}{n_i}\sum_{j\in\mathcal N_i}(\beps_\theta^{ij}-\beps_{\mathrm{ref}}^i).
    \label{eq:prior_sds_connection}
\end{equation}
Note that Eq.~\eqref{eq:prior_sds_connection} has the noise residual form of SDS guidance, with the reference noise recovered from the aggregated proposal and the priors evaluated on the aggregated scene.

\subsubsection{Capsule-based collision avoidance}
\label{sec:collision_control}

To reduce local overlap between articulated bodies, we apply bone-level collision penalties between person $i$ and every other person.
These penalties operate on joint coordinates and provide geometric control beyond the interaction-conditioned prior predictions.
We decode joint coordinates from a clean prediction that remains differentiable with respect to $\bx$.
Let $j_i^\star$ be person $i$'s first incoming neighbor. 
For person $i$'s noisy motion $\bx$ at timestep $t-1$, the $K$ joints $\mathbf J_n^i(\bx)\in\mathbb R^{K\times3}$ at frame $n$ are decoded from $F_\theta(\bx,\bar{\bx}_{t-1}^{j_i^\star},\bc_{ij_i^\star},t-1)$.
Other people's joints $\mathbf J_n^k$ are decoded from $\hat{\bx}_0(\bx_t^k)$ and held fixed during refinement of person $i$.

To control local skeletal proximity, let $\mathcal B$ contain selected bones, with endpoint joint indices $u_b,v_b$ for each $b\in\mathcal B$.
Person $i$'s bone segment is then $S_b(\mathbf J_n^i(\bx))=[\mathbf J_{n,u_b}^i(\bx),\mathbf J_{n,v_b}^i(\bx)]$.
Each bone has an importance weight $q_b$, giving pair weights $\omega_{bb'}=q_bq_{b'}$ and normalization $Z_{\mathcal B}=\sum_{b,b'\in\mathcal B}\omega_{bb'}$.
We define the capsule-based collision penalty as
\begin{align}
    \mathcal L_{\mathrm{col}}(\bx)
    &=\frac1{LZ_{\mathcal B}}\sum_{k\in V\setminus\{i\}}\sum_{n=1}^L\sum_{b,b'\in\mathcal B}\omega_{bb'}\label{eq:collision_loss}\\
    &\quad\times\left[m_{ik}-d_{\mathrm{seg}}\!\left(S_b(\mathbf J_n^i(\bx)),S_{b'}(\mathbf J_n^k)\right)\right]_+^2. \nonumber 
\end{align}
Here, $d_{\mathrm{seg}}$ is the minimum distance between two 3D bone segments, and $m_{ik}>0$ specifies their desired clearance for the person pair $(i,k)$.
The margin acts as an effective combined capsule radius, and $[z]_+=\max(z,0)$ penalizes only distances below this margin.

\subsubsection{Group layout control}
\label{sec:group_layout}

Collision avoidance does not specify which people should gather together or how distinct groups should be arranged.
Users may specify person groups $\{\mathcal G_g\}$ independently of the interaction edges, controlling group organization without prescribing absolute root positions.
Let $\mathbf r_n^i(\bx)\in\mathbb R^2$ and $\mathbf r_n^k$ be the ground-plane projections of the root joints of $\mathbf J_n^i(\bx)$ and $\mathbf J_n^k$ from Sec.~\ref{sec:collision_control}, respectively.
In addition, let $g(i)$ denote the group containing person $i$ and $\boldsymbol\mu_{g,n}(\bx)$ the mean root position of group $g$ at frame $n$.
We encourage within-group cohesion and between-group separation using the following losses:
\begin{align}
    \mathcal L_{\mathrm{coh}}(\bx)&=\frac1L\sum_{n=1}^L[\|\mathbf r_n^i(\bx)-\boldsymbol\mu_{g(i),n}(\bx)\|_2-\rho_{g(i)}]_+^2,\label{eq:group_loss}
    \\
    \mathcal L_{\mathrm{sep}}(\bx)&=\frac1L\sum_{h\ne g(i)}\sum_{n=1}^L \\
    &\quad\times [M_{g(i)h}-\|\boldsymbol\mu_{g(i),n}(\bx)-\boldsymbol\mu_{h,n}(\bx)\|_2]_+^2, \nonumber
\end{align}
where $\rho_{g(i)}$ is the permitted person-to-centroid distance and $M_{g(i)h}$ is the minimum desired distance between group centroids.
The cohesion and separation terms control collective layout, while the collision term controls local skeletal proximity within and across these groups.
These two terms are omitted for people who are not assigned to a group.

\subsection{Objective function}
\label{sec:method_algorithm}

We combine the refinement losses with nonnegative weights $\lambda$ controlling their strengths:
\begin{align}
    \mathcal L(\bx)&=\lambda_{\mathrm{prior}} \mathcal L_{\mathrm{prior}}(\bx)+\lambda_{\mathrm{col}}\mathcal L_{\mathrm{col}}(\bx) \label{eq:refinement_loss} \\
    &\quad +\lambda_{\mathrm{coh}} \mathcal L_{\mathrm{coh}}(\bx) +\lambda_{\mathrm{sep}} \mathcal L_{\mathrm{sep}}(\bx). \nonumber
\end{align}
We compute each participant's update from the same aggregated scene and apply all updates simultaneously:
\begin{equation}
    \bx_{t-1}^i=\bar{\bx}_{t-1}^i-\left.\nabla_{\bx}\mathcal L(\bx)\right|_{\bx=\bar{\bx}_{t-1}^i}.
    \label{eq:update}
\end{equation}
Algorithm~\ref{alg:graph_sampling} summarizes the sampling procedure.

\begin{algorithm}[t!]
\normalsize
\caption{\methodname{}}
\label{alg:graph_sampling}
\begin{algorithmic}[1]
\State \textbf{Inputs:} $G=(V,E)$, $\{\bc_{ij}\}$, $F_\theta$, $\{\mathcal G_g\}$, $\{\bar\alpha_t\}_{t=0}^{T}$
\State Initialize $\bx_T^i\sim\mathcal N(\mathbf0,\mathbf I)$ for all $i \in V$
\For{$t=T,\ldots,1$}
    \ForAll{$(j,i)\in E$}
        \State Compute $\by_{t-1}^{ij}$ using Eq.~\eqref{eq:reverse_proposal}
    \EndFor
    \ForAll{$i\in V$}
        \State Compute $\bar{\bx}_{t-1}^i$ using Eq.~\eqref{eq:aggregation_reverse}
        \State Compute $\hat{\bx}_0(\bx_t^i)$ using Eq.~\eqref{eq:aggregation_clean}
    \EndFor
    \ForAll{$i\in V$}
        \State Compute $\bx_{t-1}^i$ using Eq.~\eqref{eq:update}
    \EndFor
\EndFor
\State \textbf{Output:} $\mathbf X_0=(\bx_0^1,\ldots,\bx_0^N)$
\end{algorithmic}
\end{algorithm}

\section{Experiments}
\label{sec:experiments}

We evaluate the proposed method on two-person motion generation, 3-, 4-, and 5-person motion generation with bidirectional star and directed cyclic interaction graphs, and larger multi-person scene generation.
In each table, the best and second-best results are \textbf{bolded} and \underline{underlined}, respectively.
Implementation details and additional results are presented in Appendices~\ref{sec:supp_exp} and~\ref{sec:supp_qualitative}, respectively.

\subsection{Experimental setup}
\label{sec:exp_setup}

\paragraph{Evaluation protocol.}
We use the InterHuman~\cite{liang2024intergen} test set for two-person evaluation and construct 3-, 4-, and 5-person bidirectional star and directed cyclic interaction graphs for multi-person evaluation.
Unless otherwise specified, all interaction edges within each multi-person scene share a common text prompt sampled from the InterHuman test set.
We compare our method with \textit{Xu et al.}~\cite{Xu2025} and PINO~\cite{ota2025pino}, following their official configurations unless otherwise specified.

\begin{table}[t]
	\centering
	\begingroup
	\small
	\setlength{\tabcolsep}{3pt}
	\renewcommand{\arraystretch}{1.05}
	\begin{tabular}{llcccc}
		\toprule
		Prior & Method & FID $\downarrow$ & Div $\uparrow$ & MMDist $\downarrow$ & PB $\downarrow$ \\
		\midrule
		\multirow{2}{*}{in2IN}
		& \textit{Xu et al.}~\cite{Xu2025}
		& 6.094 & 7.885 & 3.815 & 0.332 \\
		& \methodname{} (Ours)
		& \textbf{5.708} & \textbf{7.923} & \textbf{3.802} & \textbf{0.247} \\
		\midrule
		\multirow{3}{*}{InterGen}
		& PINO~\cite{ota2025pino}
		& 6.370 & \underline{7.842} & \underline{3.803} & 0.480 \\
		& \textit{Xu et al.}~\cite{Xu2025}
		& \textbf{6.035} & 7.812 & 3.813 & \underline{0.379} \\
		& \methodname{} (Ours)
		& \underline{6.312} & \textbf{7.887} & \textbf{3.801} & \textbf{0.281} \\
		\bottomrule
	\end{tabular}
	\endgroup
	\vspace{-2mm}
	\caption{\textbf{Quantitative comparison for two-person motion generation.}
		We use two distinct coupled motion diffusion priors.
		Our method shows superior performance against baselines~\cite{Xu2025, ota2025pino}.}
	\label{tab:coupled_prior}
	\vspace{-3mm}
\end{table}

\begin{figure}[t]
	\centering
	\includegraphics[width=1.0\linewidth]{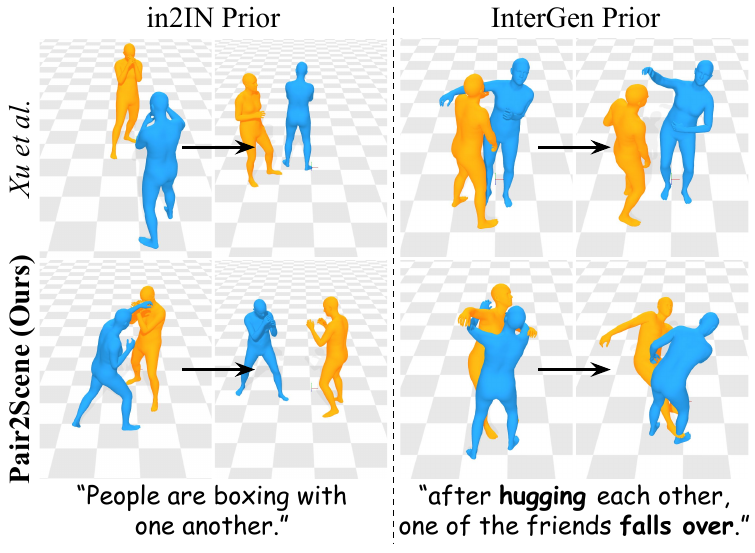}
	\vspace{-6mm}
	\caption{
		\textbf{Qualitative comparison between \textit{Xu et al.}~\cite{Xu2025} and our method for two-person motion generation using in2IN~\cite{ruiz2024in2in} (left) and InterGen~\cite{liang2024intergen} (right) priors.}
		(Left) \methodname~generates motion aligned with the ``boxing'' prompt, while \textit{Xu et al.} fail to keep the corresponding motion.   
		(Right) Our method captures the ``falls over'' outcome specified by the prompt.
	}
	\vspace{-2mm}
	\label{fig:coupled_prior_qual}
\end{figure}

\paragraph{Metrics.}
We follow the evaluation protocol of prior works~\cite{Xu2025, liang2024intergen}.
For two-person motion generation, we report FID, Diversity (Div), and MultiModal Distance (MMDist) to measure distributional quality, motion variation, and text--motion alignment, respectively.
We additionally report Penetration Bone Level (PB) in meters, which sums inter-person skeletal collision depths. 
For multi-person motion generation, we report PB together with per-frame contact points (Contact) and Contact frame rate (CFrame)~\cite{Xu2025} after fitting the SMPL~\cite{SMPL:2015} model to the generated motions.
Contact denotes the average number of inter-person mesh contacts per person-pair frame, whereas CFrame is the percentage of person-pair frames containing at least one mesh collision.
We additionally evaluate text alignment, motion naturalness, and overall preference through a perceptual user study.

\subsection{Two-person motion generation}
\label{sec:exp_coupled_prior}

Although multi-person synthesis is our main focus (Sec.~\ref{sec:exp_cycle}), we first evaluate two-person generation to verify that our method preserves the semantic alignment and motion quality of the underlying coupled prior.
To test our method across different priors, we use two distinct coupled motion diffusion priors: in2IN~\cite{ruiz2024in2in} and InterGen~\cite{liang2024intergen}.
The original in2IN generator additionally requires person-specific action prompts, so we exclude it from the direct comparison to avoid unequal text supervision.
For \textit{Xu et al.}~\cite{Xu2025} and our method, we use only the shared interaction prompt with the in2IN prior.
Table~\ref{tab:coupled_prior} summarizes the quantitative results.
For both priors, our method achieves the strongest overall performance across the evaluated metrics. 
Figure~\ref{fig:coupled_prior_qual} provides a qualitative comparison.
As shown, the generated motions exhibit plausible inter-person interactions while remaining well aligned with the given text prompts.

\begin{figure}[t]
	\centering
	\includegraphics[width=\columnwidth]{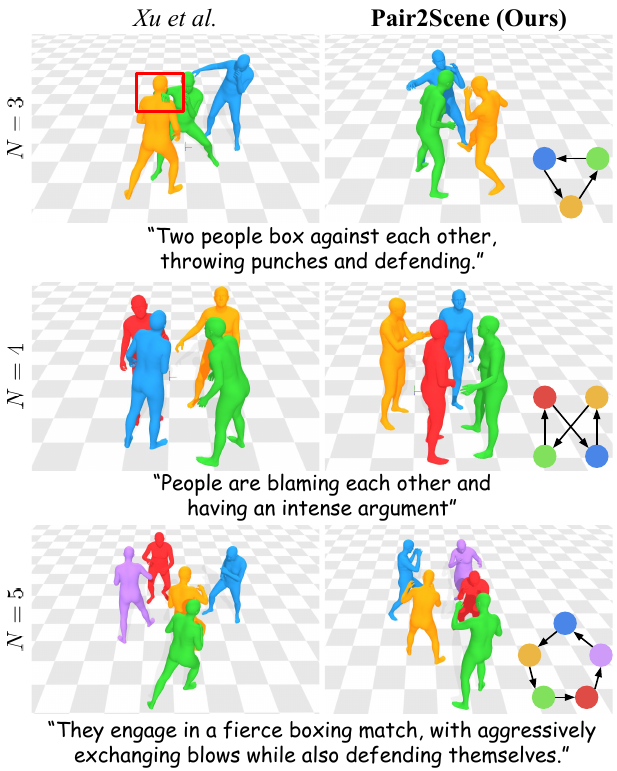}
	\caption{
		\textbf{Qualitative comparison on directed cyclic graphs.}
		An edge $i \to j$ indicates that person $j$ is conditioned on and influenced by person $i$ when realizing the specified interaction.
		Thus, in the first row, the blue-to-yellow edge requires the yellow person to face the blue person while boxing, as illustrated in the figure.
		(Row 1) The result of \textit{Xu et al.}~\cite{Xu2025} exhibits an inter-person collision.
		(Rows 2 and 3) Our method produces more coordinated and prompt-consistent interactions across the cycle, with clearer person-to-person engagement.
	}
	\label{fig:cyclic_qual}
	\vspace{-4mm}
\end{figure}

\subsection{Multi-person motion generation}
\label{sec:exp_cycle}

We compare 3-, 4-, and 5-person motion generation on bidirectional star and directed cyclic interaction graphs, and also evaluate larger multi-person scenes.
Throughout this evaluation, we use InterGen~\cite{liang2024intergen} as the underlying coupled motion diffusion prior.
Since InterGen and in2IN~\cite{ruiz2024in2in} generate only two-person motions, we use \textit{Xu et al.}~\cite{Xu2025} as the primary multi-person baseline.
We additionally compare with PINO~\cite{ota2025pino} on star graphs, but exclude it from cyclic graphs because its sequential pivot-centered generation does not directly support a closed directed cycle.

\paragraph{Directed cyclic graphs.}
A cyclic graph forms a ring in which each person is conditioned on its predecessor and serves as the conditioning person for its successor.
We evaluate cycles with 3, 4, and 5 people using a common interaction prompt across all edges.
Since this topology does not provide a natural group partition, we do not apply group layout control in this setting.
Table~\ref{tab:cyclic_generation} compares our method with \textit{Xu et al.}
Our method consistently achieves the best overall results as the number of people increases.
In addition, Figure~\ref{fig:cyclic_qual} shows qualitative results on directed cyclic graphs.
The generated motions preserve plausible interactions along the closed cycle without sacrificing the coherence of individual motion sequences.

\begin{table}[t]
    \centering
    \begingroup
    \small
    \setlength{\tabcolsep}{1.5pt}
    \renewcommand{\arraystretch}{1.08}
    \begin{tabular*}{\columnwidth}{@{\extracolsep{\fill}}clccc@{}}
        \toprule
        $N$ & Method & {PB} $\downarrow$ & Contact $\downarrow$ & CFrame (\%) $\downarrow$  \\
        \midrule
        \multirow{2}{*}{3} & \textit{Xu et al.}~\cite{Xu2025} & 2.153 & 151.254 & 31.106 \\
        & \methodname{} (Ours) & \textbf{0.735} & \textbf{66.704} & \textbf{25.225}  \\
        \midrule
        \multirow{2}{*}{4} & \textit{Xu et al.}~\cite{Xu2025} & 0.642 & 49.372 & \textbf{12.546}  \\
        & \methodname{} (Ours) & \textbf{0.348} & \textbf{34.329} & 13.661  \\
        \midrule
        \multirow{2}{*}{5} & \textit{Xu et al.}~\cite{Xu2025} & 0.557 & 40.152 & 10.090  \\
        & \methodname{} (Ours) & \textbf{0.230} & \textbf{21.124} & \textbf{8.467} \\
        \bottomrule
    \end{tabular*}
    \endgroup
    \vspace{-2mm}
    \caption{\textbf{Quantitative comparison on directed cyclic graphs.}
    \methodname{} achieves superior results across different group sizes, consistently reducing penetration and contact errors.}
    \vspace{-2mm}
    \label{tab:cyclic_generation}
\end{table}

\begin{figure*}[t]
    \centering
    \includegraphics[width=1.0\textwidth]{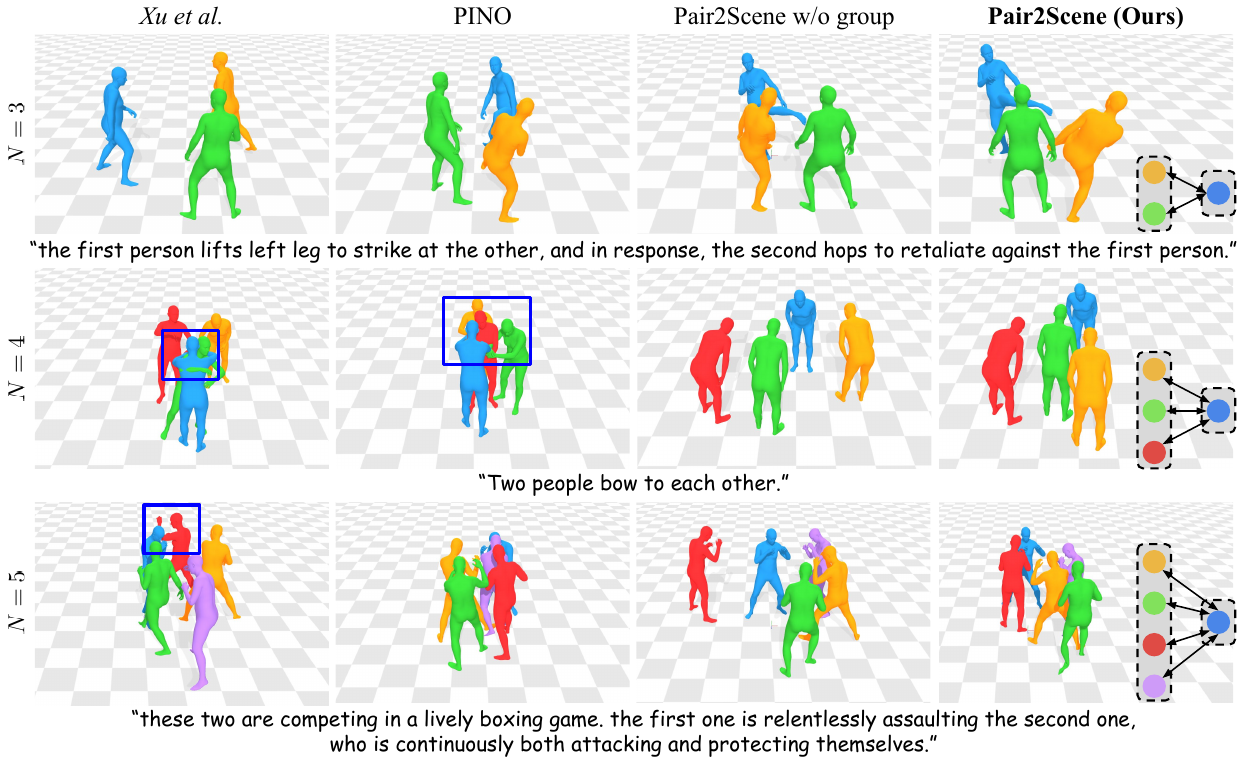}
    \vspace{-7mm}
    \caption{
    \textbf{Qualitative comparison on bidirectional star graphs.}
    Our method consistently satisfies the text-specified interactions while preserving high motion fidelity: it realizes (Row 1) the ``left-leg lift'', (Row 2) the ``bowing interaction'', and (Row 3) the ``lively boxing game''.
    The variant without group layout control also produces plausible motions that follow the interaction-graph structure, while group layout control encourages the user-specified group organization.
    In contrast, results from \textit{Xu et al.} at $N=4$ and $N=5$ miss key text-specified actions, while PINO at $N=4$ and $N=5$ produces severe inter-person collisions.
    }
    \vspace{-3mm}
    \label{fig:star_qual}
\end{figure*}

\begin{table}[t]
    \centering
    \begingroup
    \small
    \setlength{\tabcolsep}{5.0pt}
    \renewcommand{\arraystretch}{1.08}
    \resizebox{\columnwidth}{!}{
    \begin{tabular}{@{}c@{\hspace{4pt}}lccc@{}}
        \toprule
        $N$ & Method & {PB} $\downarrow$ & Contact $\downarrow$ & CFrame (\%) $\downarrow$ \\
        \midrule
        \multirow{4}{*}{3}
        & PINO~\cite{ota2025pino} & 0.970 & 76.544 & 26.906 \\
        & \textit{Xu et al.}~\cite{Xu2025} & 0.551 & 49.023 & 14.030 \\
        & \methodname{} w/o group & \underline{0.295} & \underline{30.107} & \underline{12.875} \\
        & \methodname{} (Ours) & \textbf{0.102} & \textbf{13.998} & \textbf{6.789} \\
        \midrule
        \multirow{4}{*}{4}
        & PINO~\cite{ota2025pino} & 0.967 & 74.842 & 26.357 \\
        & \textit{Xu et al.}~\cite{Xu2025} & 0.428 & 31.580 & \underline{8.923} \\
        & \methodname{} w/o group & \underline{0.239} & \underline{22.888} & 9.821 \\
        & \methodname{} (Ours) & \textbf{0.134} & \textbf{15.552} & \textbf{8.190} \\
        \midrule
        \multirow{4}{*}{5}
        & PINO~\cite{ota2025pino} & 0.975 & 75.531 & 26.303 \\
        & \textit{Xu et al.}~\cite{Xu2025} & 0.334 & 26.161 & \textbf{7.475} \\
        & \methodname{} w/o group & \underline{0.173} & \underline{17.951} & \underline{7.559} \\
        & \methodname{} (Ours) & \textbf{0.156} & \textbf{16.972} & 8.822 \\
        \bottomrule
    \end{tabular}
    }
    \endgroup
    \vspace{-2mm}
    \caption{\textbf{Quantitative comparison on bidirectional star graphs.}
    Our method shows strong overall performance.} 
    \vspace{-6mm}
    \label{tab:star_generation}
\end{table}

\paragraph{Bidirectional star graphs.}
\label{sec:exp_star}
A star graph connects one central person to every other person.
At each denoising step, the central person's motion is updated by aggregating pairwise proposals conditioned on all leaf nodes, while each leaf person's motion is conditioned on the center.
We evaluate star graphs with 3, 4, and 5 people using a common interaction prompt across all edges.
In this experiment, PINO follows its native directional and ordered pivot-centered process for a fair comparison, whereas \textit{Xu et al.} and our method model every center--leaf relation bidirectionally.
For the proposed method, we define two groups by assigning person 1 to one group and all remaining people to the other.
Table~\ref{tab:star_generation} presents a quantitative comparison with the baselines.
Our method achieves the best overall results across the evaluated metrics and different values of $N$.
Figure~\ref{fig:star_qual} presents the corresponding qualitative comparison.
When group layout control is applied, the generated motions maintain plausible interactions between the central person and each surrounding person while preserving coherent motion across the scene.

\paragraph{Distinct interactions within a scene.}
Beyond the evaluations using the same prompt across all edges, we evaluate three-person bidirectional star graphs in which the central person engages in a different interaction with each of the other two people.
We construct 50 scenes, each conditioned on two distinct interaction prompts generated using ChatGPT.
As shown in Table~\ref{tab:distinct_interactions}, our method achieves lower collision-related metrics than the baselines.
Qualitative results are presented in Appendix~\ref{sec:supp_qualitative}.
These results support the applicability of \methodname{} to scenes containing distinct pairwise interactions.

\begin{table}[t]
    \centering
    \begingroup
    \small
    \setlength{\tabcolsep}{10pt}
    \renewcommand{\arraystretch}{1.08}
    \resizebox{\columnwidth}{!}{
    \begin{tabular}{@{}lccc@{}}
        \toprule
        Method & PB $\downarrow$ & Contact $\downarrow$ & CFrame (\%) $\downarrow$ \\
        \midrule
        PINO~\cite{ota2025pino} & 0.545 & \underline{48.350} & 18.394 \\
        \textit{Xu et al.}~\cite{Xu2025} & \underline{0.524} & 54.834 & \underline{11.473} \\
        \methodname{} (Ours) & \textbf{0.114} & \textbf{11.626} & \textbf{5.279} \\
        \bottomrule
    \end{tabular}
    }
    \endgroup
    \vspace{-3mm}
    \caption{\textbf{Quantitative comparison with distinct interaction prompts.}
    Our method achieves the best performance against baselines~\cite{ota2025pino, Xu2025}.}
    \vspace{-5mm}
    \label{tab:distinct_interactions}
\end{table}

\begin{figure}[t!]
    \centering
    \includegraphics[width=\linewidth]{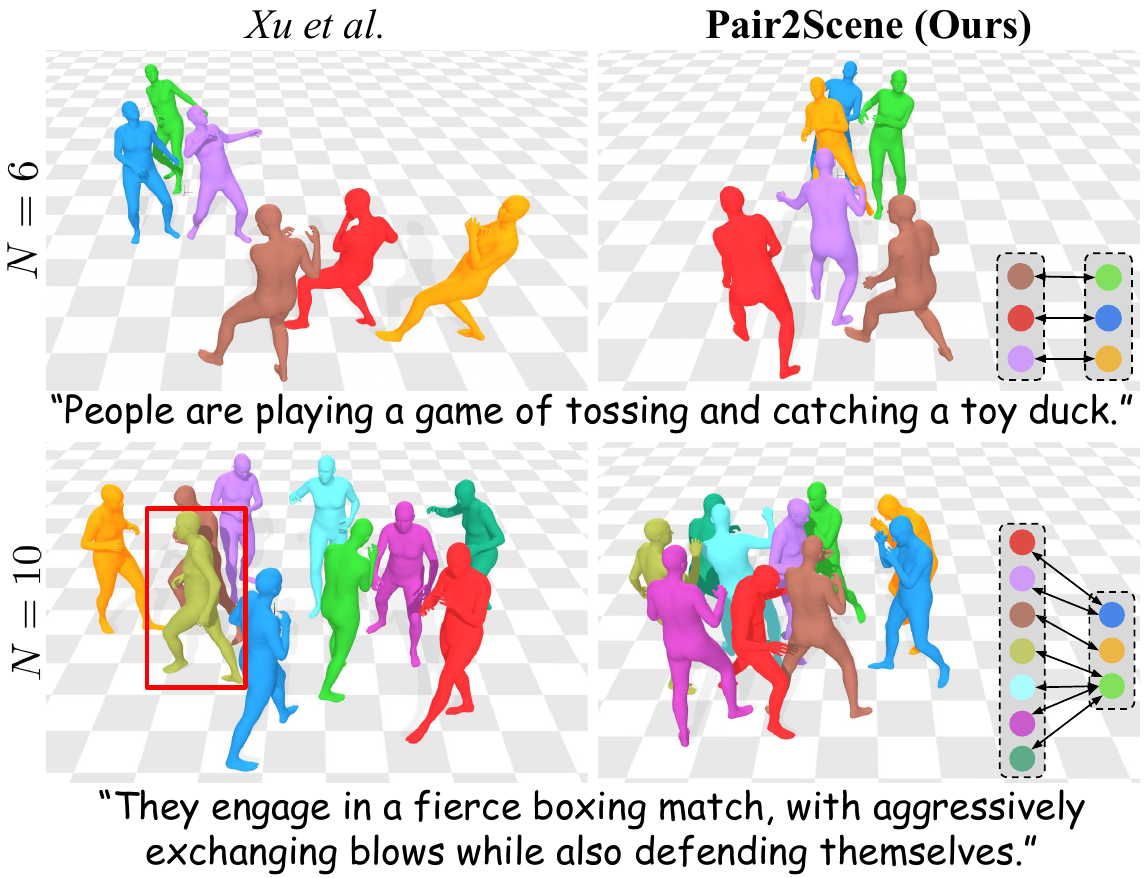}
    \vspace{-6mm}
    \caption{
    \textbf{Qualitative comparison with \textit{Xu et al.}~\cite{Xu2025} on larger multi-person scenes ($N \in \{6,10\}$).}
    (Top) Our result maintains more consistent pairwise interactions and spatial organization throughout the scene.
    (Bottom) \methodname~produces clearer pairwise engagement while preserving the prescribed interaction-graph structure across all participants.
    Unlike the baseline, the proposed method additionally respects the optional group-layout specification, providing scene-level controllability.
    }
    \label{fig:large_scene_qual}
    \vspace{-1mm}
\end{figure}

\paragraph{Larger multi-person scenes.}
Figure~\ref{fig:teaser} further demonstrates our method on larger multi-person scenes with $N=4$, $6$, $7$, and $10$.
An additional comparison with \textit{Xu et al.}~\cite{Xu2025} on larger interaction graphs is presented in Figure~\ref{fig:large_scene_qual}.
Across both scenarios, our method more faithfully preserves the prescribed graph structure, producing motions that realize the intended pairwise interactions.
In addition, our method supports controllable group layouts in these larger scenes, a capability not provided by the baseline.

\begin{figure}[h!]
	\centering
	\includegraphics[width=\columnwidth]{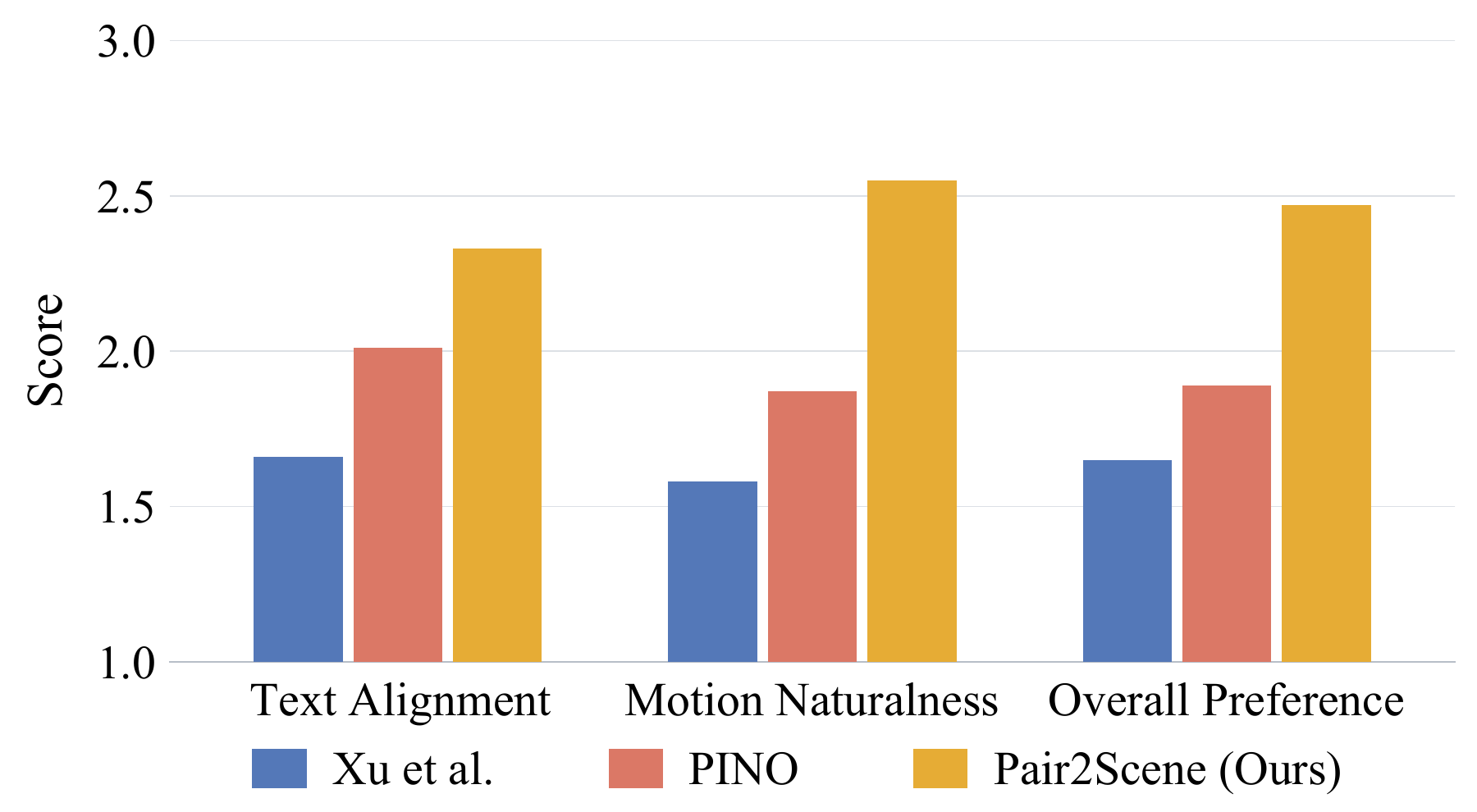}
	\vspace{-4mm}
	\caption{
		\textbf{Quantitative user study results}. 
		We compare \textit{Xu et al.}~\cite{Xu2025}, PINO~\cite{ota2025pino}, and our method on text alignment, motion naturalness, and overall preference. 
		Higher scores are better.
	}
	\vspace{-3mm}
	\label{fig:user_study}
\end{figure}

\subsection{Perceptual user study}
\label{sec:exp_user_study}

We conducted a user study with 43 participants to evaluate the perceptual quality of generated multi-person interaction scenes, beyond the collision-related metrics reported in Tables~\ref{tab:cyclic_generation} -- ~\ref{tab:distinct_interactions}.
Participants compared results from PINO~\cite{ota2025pino}, \textit{Xu et al.}~\cite{Xu2025}, and \methodname{} on six scenes with bidirectional star interaction graphs.
For each scene, participants ranked the results separately according to (a) text alignment, (b) motion naturalness, and (c) overall preference. 
Text alignment evaluates whether the performed actions are consistent with the text prompt. 
Motion naturalness quantifies movement smoothness, physically plausible contact, and the absence of unnatural collisions.
Overall preference assesses the participants' judgments of the overall motion quality.
We assigned 3, 2, and 1 points to first-, second-, and third-place rankings, respectively.
As shown in Figure~\ref{fig:user_study}, \methodname{} achieves the best scores, demonstrating its superior perceptual quality.
Details of the user study are presented in Appendix~\ref{sec:supp_user_study}.

\subsection{Additional analysis}
\label{sec:exp_ablation}

\paragraph{Computational efficiency.}
We evaluate runtime and GPU VRAM usage for generating interactions involving 3--5 people on a single NVIDIA A6000 GPU, using the official sampling procedure for each method. 
Table~\ref{tab:computational_budget} summarizes the results. 
Notably, our method achieves the lowest runtime and memory usage among the compared methods, demonstrating the computational efficiency of the proposed method.

\begin{table}[t]
    \centering
    \begingroup
    \small
    \setlength{\tabcolsep}{1pt}
    \renewcommand{\arraystretch}{1.0}
    \begin{tabular*}{\columnwidth}{@{\extracolsep{\fill}}clccc@{}}
        \toprule
        $N$ & Metric & \textit{Xu et al.}~\cite{Xu2025} & PINO~\cite{ota2025pino} & \methodname{} (Ours) \\
        \midrule
        \multirow{2}{*}{3}
        & Runtime (s) $\downarrow$ & 357.90 & \underline{89.02} & \textbf{56.25} \\
        & Memory (GB) $\downarrow$ & \underline{2.07} & 23.21 & \textbf{1.69} \\
        \midrule
        \multirow{2}{*}{4}
        & Runtime (s) $\downarrow$ & 534.80 & \underline{299.38} & \textbf{80.73} \\
        & Memory (GB) $\downarrow$ & \underline{2.46} & 23.21 & \textbf{1.70} \\
        \midrule
        \multirow{2}{*}{5}
        & Runtime (s) $\downarrow$ & 733.59 & \underline{371.47} & \textbf{104.90} \\
        & Memory (GB) $\downarrow$ & \underline{2.86} & 23.21 & \textbf{1.71} \\
        \bottomrule
    \end{tabular*}
    \endgroup
    \vspace{-2mm}
    \caption{\textbf{Quantitative comparison on computational cost.}
    Our method achieves the lowest runtime and GPU VRAM usage.}
    \vspace{-2mm}
    \label{tab:computational_budget}
\end{table}

\paragraph{Ablation study.}

We evaluate the effects of prior alignment and capsule-based collision avoidance on bidirectional star graphs with 3, 4, and 5 people using the InterGen~\cite{liang2024intergen} prior.
Note that the effects of group layout control are evaluated separately in Table~\ref{tab:star_generation}.
Table~\ref{tab:ablation} shows the quantitative results of the ablation study.
Using all components provides the best overall performance across the evaluated metrics.
Removing either refinement term degrades overall performance.
These results demonstrate the importance of capsule-based collision avoidance and suggest that prior alignment contributes to further improvements in overall motion quality.

\begin{table}[t]
    \centering
    \begingroup
    \small
    \setlength{\tabcolsep}{1.0pt}
    \renewcommand{\arraystretch}{1.08}
    \begin{tabular*}{\columnwidth}{@{\extracolsep{\fill}}clcccc@{}}
        \toprule
        $N$ & Method & Div $\uparrow$ & PB $\downarrow$ & Contact $\downarrow$ & CFrame (\%) $\downarrow$ \\
        \midrule
        \multirow{3}{*}{3}
        & w/o $\mathcal{L}_{\mathrm{prior}}$ & \textbf{6.978} & \textbf{0.102} & \underline{14.046} & \underline{6.870} \\
        & w/o $\mathcal{L}_{\mathrm{col}}$ & 6.905 & 4.957 & 188.303 & 25.621 \\
        & \methodname{} (Ours) & \underline{6.977} & \textbf{0.102} & \textbf{13.998} & \textbf{6.789} \\
        \midrule
        \multirow{3}{*}{4}
        & w/o $\mathcal{L}_{\mathrm{prior}}$ & \underline{6.937} & \underline{0.135} & \underline{15.659} & \underline{8.235} \\
        & w/o $\mathcal{L}_{\mathrm{col}}$ & 6.886 & 7.258 & 287.850 & 36.617 \\
        & \methodname{} (Ours) & \textbf{6.939} & \textbf{0.134} & \textbf{15.552} & \textbf{8.190} \\
        \midrule
        \multirow{3}{*}{5}
        & w/o $\mathcal{L}_{\mathrm{prior}}$ & \underline{6.890} & \underline{0.158} & \underline{17.054} & \underline{8.864} \\
        & w/o $\mathcal{L}_{\mathrm{col}}$ & 6.812 & 9.367 & 356.412 & 43.751 \\
        & \methodname{} (Ours) & \textbf{6.891} & \textbf{0.156} & \textbf{16.972} & \textbf{8.822} \\
        \bottomrule
    \end{tabular*}
    \endgroup
    \vspace{-2mm}
    \caption{\textbf{Quantitative ablation study results.} We analyze the effectiveness of the prior alignment ($\mathcal{L}_{\mathrm{prior}}$) and capsule-based collision avoidance ($\mathcal{L}_{\mathrm{col}}$) terms. Using all components provides strong overall performance across the evaluated metrics.}
    \vspace{-3mm}
    \label{tab:ablation}
\end{table}

\section{Conclusion}
\label{sec:conclusion}
This paper introduces \methodname, a training-free framework for synthesizing multi-person motion from an edge-labeled interaction graph using a pretrained coupled motion diffusion prior.
Our method combines pairwise proposals through likelihood-based proposal aggregation, then jointly refines the resulting motions using prior alignment, capsule-based collision avoidance, and user-specified group layout control.
Experiments on motion generation with various interaction graphs and group-layout scenarios demonstrate strong performance across perceptual and physical quality metrics.

{
    \small
    \bibliographystyle{ieeenat_fullname}
    \bibliography{main}
}


\maketitlesupplementary
\appendix

\section{Implementation details}
\label{sec:supp_exp}

\paragraph{Data and motion representation.}
The official InterHuman test split~\cite{liang2024intergen} is used for two-person evaluation and multi-person scenes with a shared interaction prompt.
All motions use the global 262-dimensional InterHuman motion representation at 30 frames per second.
For scenes in which all interaction edges share the same prompt, we select 100 distinct test captions.
The distinct-interaction evaluation comprises 50 scenes, each conditioned on two different prompts generated with ChatGPT.

\paragraph{Motion diffusion prior and sampling.}
Unless otherwise stated, the pretrained InterGen model~\cite{liang2024intergen} serves as the motion diffusion prior.
For our method, we use deterministic DDIM sampling~\cite{song2020denoising} with 50 sampling steps and a classifier-free guidance~\cite{ho2022classifier} scale of 3.5.
We apply post-aggregation refinement at all 50 DDIM steps.
At the final sampling step, DDIM produces a clean-motion proposal, while refinement uses the smallest scheduler timestep for both the prior queries and the noise coefficients.
The corresponding cumulative diffusion coefficient is strictly less than one, so the denominators in Eqs.~\eqref{eq:noise_estimates} and~\eqref{eq:prior_noise_estimate} remain nonzero.
Experiments with the in2IN~\cite{ruiz2024in2in} prior use the official pretrained model and 50 deterministic DDIM steps.
Since the comparison uses only the shared interaction text, we set the guidance weights for the full, interaction, and individual conditions to $(0,4,0)$, respectively.

\paragraph{Hyperparameters.}
Table~\ref{tab:supp_hparams} summarizes the hyperparameters.
Note that we define a person pair $(i,k)$ as related if the interaction graph contains a direct edge in either direction, namely $(i,k)\in E$ or $(k,i)\in E$, and as unrelated otherwise.

\begin{table}[h!]
    \centering
    \small
    \setlength{\tabcolsep}{8pt}
    \renewcommand{\arraystretch}{1.0}
    \begin{tabular}{@{}ll@{}}
        \toprule
        Component & Value \\
        \midrule
        Collision weight $\lambda_{\mathrm{col}}$ & $1000$ \\
        Related-pair margin $m_{ik}$ & $0.3$ m \\
        Unrelated-pair margin $m_{ik}$ & $0.5$ m \\
        Group-cohesion weight $\lambda_{\mathrm{coh}}$ & $100$ \\
        Group-cohesion radius $\rho_{g(i)}$ & $0.6$ m \\
        Group-separation weight $\lambda_{\mathrm{sep}}$ & $100$ \\
        Group-separation margin $M_{g(i)h}$ & $1.0$ m \\
        \bottomrule
    \end{tabular}
    \vspace{-2mm}
    \caption{Default hyperparameters of \methodname{}.}
    \vspace{-6mm}
    \label{tab:supp_hparams}
\end{table}

\paragraph{Capsule-based collision avoidance and group layout control.}
The collision loss uses bones from both legs, the torso and head, and both arms, with per-bone weights summarized in Table~\ref{tab:supp_bone_weights}.
For each person pair, the collision loss averages squared hinge penalties over frames and takes a weighted average over bone pairs.
For group layout control, the cohesion loss penalizes root positions more than $0.6$ m from their group centroid, while the separation loss penalizes group centroids less than $1.0$ m apart in the horizontal plane.

\begin{table}[h!]
    \centering
    \small
    \setlength{\tabcolsep}{8pt}
    \renewcommand{\arraystretch}{1.0}
    \begin{tabular}{@{}llc@{}}
        \toprule
        Region & Bone & Weight \\
        \midrule
        \multirow{4}{*}{Legs} & Pelvis--hip & $0.9$ \\
        & Hip--knee & $0.9$ \\
        & Knee--ankle & $0.8$ \\
        & Ankle--foot & $0.7$ \\
        \addlinespace[1pt]
        \multirow{5}{*}{Torso/head} & Pelvis--lower spine & $1.0$ \\
        & Lower--middle spine & $1.0$ \\
        & Middle--upper spine & $1.0$ \\
        & Upper spine--neck & $0.9$ \\
        & Neck--head & $0.8$ \\
        \addlinespace[1pt]
        \multirow{4}{*}{Arms} & Upper torso--shoulder & $0.5$ \\
        & Shoulder--elbow & $0.4$ \\
        & Elbow--wrist & $0.3$ \\
        & Wrist--hand & $0.2$ \\
        \bottomrule
    \end{tabular}
    \caption{Per-bone weights used by capsule-based collision avoidance.}
    \vspace{-6mm}
    \label{tab:supp_bone_weights}
\end{table}

\paragraph{Baselines.}
For \textit{Xu et al.}~\cite{Xu2025}, we follow the default configuration described in the original paper.
Two-person motion generation uses DDIM sampling with 50 reverse steps.
For multi-person generation, this baseline uses a 1,000-step DDPM schedule~\cite{ho2020denoising} with a classifier-free guidance scale of 3.5, a root-collision margin of $0.8$ m for diffusion timesteps at most 700, and graph-interaction guidance with a weight of $0.6$ and a threshold of $0.4$ for diffusion timesteps at most 100.
For PINO~\cite{ota2025pino}, we follow the configuration detailed in the original paper.
It uses 50 deterministic DDIM steps, a classifier-free guidance scale of 3.5, the Adam optimizer with a learning rate of $0.003$, 100 optimization iterations, an early-stopping tolerance of $10^{-6}$, and a root-overlap distance of $0.30$ m.
Note that all experiments with our method use DDIM sampling with 50 reverse steps.

\paragraph{Metrics.}
We compute MMDist as the mean Euclidean distance between matched text and motion embeddings extracted by the pretrained InterCLIP evaluator. 
Penetration Bone Level (PB) is computed using a $0.02$ m skeletal-capsule radius and averaged over samples for two-person evaluation and over all unordered person pairs for multi-person evaluation.
For Contact and CFrame~\cite{Xu2025}, we fit all people jointly to the SMPL model~\cite{SMPL:2015}. 
Contact is the total number of mesh contacts divided by the number of unordered person-pair frames, and CFrame is the percentage of those person-pair frames containing at least one collision.

\section{Additional qualitative results}
\label{sec:supp_qualitative}

\begin{figure}[!htbp]
    \centering
    \includegraphics[width=\columnwidth]{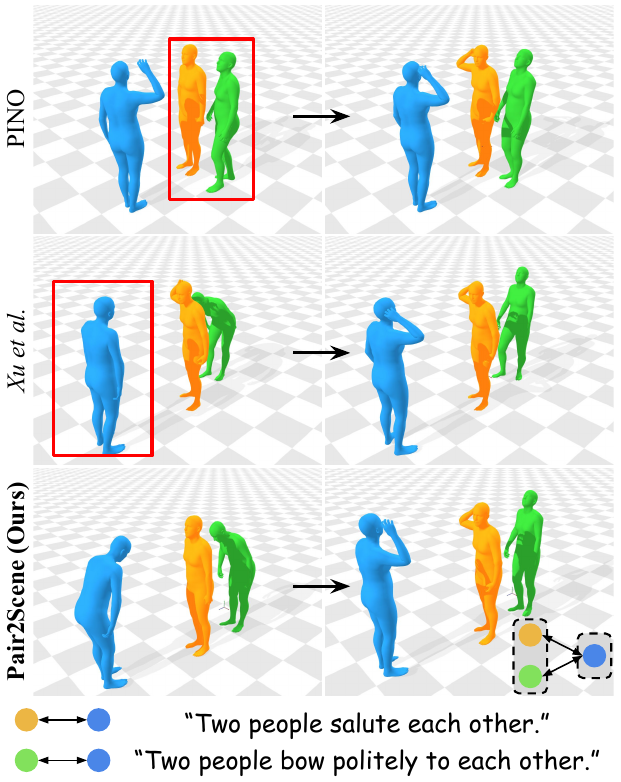}
    \caption{\textbf{Qualitative comparison on bidirectional star graphs with distinct interaction prompts.}
    PINO and \textit{Xu et al.} do not produce a clear bowing interaction for the specified pair.
    In contrast, our method realizes both the blue--orange saluting interaction and the blue--green bowing interaction within the same scene.
    Red boxes highlight the baselines' failure to realize the intended bowing interaction.}
    \vspace{-2mm}
    \label{fig:supp_distinct_interactions}
\end{figure}

Figure~\ref{fig:supp_distinct_interactions} compares PINO~\cite{ota2025pino}, \textit{Xu et al.}~\cite{Xu2025}, and our method on a three-person bidirectional star graph with two distinct interaction prompts.
The blue central person is instructed to salute the orange person and bow politely to the green person.
PINO and \textit{Xu et al.} do not clearly realize the bowing interaction for the specified pair, whereas our method follows both interaction descriptions with the correct partners.

We provide qualitative video comparisons on the project website.
For visualization, we obtain human meshes by fitting SMPL-H~\cite{MANO:SIGGRAPHASIA:2017} parameters to the generated motions.

\section{Details of the user study}
\label{sec:supp_user_study}

A total of 43 participants took part in the user study.
Each participant ranked the videos produced by \textit{Xu et al.}, PINO, and our method according to (a) text alignment, (b) motion naturalness, and (c) overall preference.
The study comprised six scenes with bidirectional star interaction graphs.
Specifically, we used the following questions for evaluation:
\begin{itemize}
    \item \textbf{(a) Text alignment}: How well do the actions and interactions of each connected pair match the text prompt?
    Evaluate the specified pairs rather than the scene as a whole. 
    \item \textbf{(b) Motion naturalness}: How natural and physically believable are the movements?
    Consider smooth motion, realistic contact, and unnatural collisions, such as limbs passing through another person.
    Intentional contact, such as hugging or punching, is acceptable when physically believable. 
    \item \textbf{(c) Overall preference}: Which video do you prefer overall?
    Consider motion quality, interactions, and noticeable visual artifacts.
\end{itemize}

\section{Limitations}
\label{sec:supp_limitations}

The motions generated by the proposed method depend on the coverage of its coupled motion prior and may reflect biases inherited from that prior.
Highly complex higher-order behaviors or conflicting edge specifications may remain challenging for our method, which composes pairwise relations.

\section{Societal impact}
\label{sec:supp_societal_impact}

By reducing the effort required to create coordinated multi-person motion, our method can support character animation, simulation, and previsualization.
Human creators can use it to rapidly prototype complex group interactions before investing in costly motion capture or labor-intensive manual animation.

\end{document}